\documentclass[11pt]{article}
\usepackage[margin=1in]{geometry}
\usepackage[authoryear,round]{natbib}
\usepackage{lmodern}
\usepackage[T1]{fontenc}
\usepackage[utf8]{inputenc}
\usepackage{latexsym}
\usepackage{booktabs}
\usepackage{graphicx}
\usepackage{amsmath}
\usepackage{amssymb}
\usepackage{xcolor}
\PassOptionsToPackage{hyphens}{url}
\usepackage{url}
\graphicspath{{figures/}{./}}

\makeatletter
\renewcommand{\paragraph}{%
  \@startsection{paragraph}{4}{\z@}%
    {1.2ex \@plus 0.5ex \@minus 0.3ex}{-0.6em}{\normalfont\normalsize\bfseries}}
\renewcommand{\maketitle}{%
  \begin{center}
    {\LARGE\bfseries \@title \par}\vspace{1em}
    {\large \@author \par}\vspace{1.5em}
  \end{center}}
\newcommand{\FloatBarrier}{\par\ifx\@deferlist\@empty\else\clearpage\fi}
\makeatother
\renewenvironment{abstract}{%
  \begin{center}\bfseries Abstract\end{center}\begin{quote}\small}{\end{quote}}
\title{Distributed MoE Pretraining with DiLoCo: Routing Stability Under Infrequent Synchronization}
\author{
  Esther Xin \\
  Independent Researcher \\
  \texttt{yixin@microsoft.com} \\
  {\small Code and data: \url{https://github.com/ethxin0011/DiLoCoMoE_Parallelism}}
}
\begin{document}
\maketitle
\begin{abstract}
Training a large model across many machines is often limited by how much those machines can talk to
each other. Low-communication methods such as DiLoCo let each worker train on its own for many steps
and only then average what the workers have learned. Mixture-of-Experts (MoE) models look like a risky
fit for this: each token visits only a few experts, so workers might drift apart in which experts they
use, and averaging might upset load balance and the roles experts have taken on. We test this directly.
We pretrain a small MoE language model (about 78M parameters, 17M active per token) from scratch on
FineWeb-Edu with DiLoCo-style data parallelism across 2 or 4 workers, sync intervals of 16 to 256 steps,
two load-balancing methods, and several ways of splitting the sync between the router, the MoE layers
and the shared layers. Every MoE result is compared with a dense model of the same active size,
35 training runs in all. Four findings stand out. (1) The extra cost an MoE pays under DiLoCo, beyond
what a dense model pays, is small (0.02--0.03 in validation loss), does not grow with the sync interval,
and holds across seeds, balancing methods and outer learning rates. (2) Routers stay aligned: late in
training, workers choose the same experts 94--97\% of the time, and averaging keeps load balance and
expert specialization intact. (3) The real danger is letting the MoE layers sync less often than the
shared layers. It looks attractive because the experts hold about 72\% of the parameters, but it raises
validation loss by up to 0.95 compared with syncing everything at the same interval, and it does worse
than simply syncing everything less often while sending more data. (4) Fixes aimed at the router---syncing
it more often, weighting experts by token counts, or changing how the balancing bias is merged---make no
measurable difference. The practical rule is simple: keep the MoE layers in lockstep with the shared
layers, and save bandwidth by syncing everything less often.
\end{abstract}
\section{Introduction}
\label{sec:intro}
The usual way to train a language model on many accelerators is data parallelism: every worker holds a
copy of the model, processes a slice of the batch, and the workers average their gradients after every
step. That average needs fast links between all machines. When the machines sit in different buildings,
regions or clouds, the network becomes the bottleneck. Low-communication methods relax this. In
DiLoCo \citep{douillard2023diloco}, which builds on local SGD and federated averaging
\citep{stich2019localsgd,mcmahan2017fedavg}, each worker takes $H$ optimizer steps on its own data and
only then do the workers combine their changes. With $H$ in the hundreds, the network carries hundreds of
times less traffic. Recent variants stream the sync in pieces, compress what is sent, or let workers run
without waiting for each other \citep{douillard2025streaming,sarfi2025sparseloco,douillard2026decoupled}.

At the same time, most new large models are Mixture-of-Experts (MoE) models
\citep{shazeer2017moe,lepikhin2021gshard,fedus2022switch,dai2024deepseekmoe,yang2025qwen3}. In an MoE,
the feed-forward part of each layer is split into many \emph{experts}, and a small \emph{router} sends
each token to only a few of them. This raises a natural worry. While workers train apart, each one only
sees its own tokens. Its router may learn to send tokens to different experts than another worker's
router, and each expert is updated only by the tokens that reach it. When the workers are averaged, the
result could be a router that no longer matches its experts, overloaded experts, or experts whose roles
have been blurred together. Earlier work has run DiLoCo-style methods on MoE models and reported good
loss \citep{sarfi2025sparseloco,douillard2026decoupled}, but it has not looked inside the model to ask
whether these problems happen, or how much of DiLoCo's cost is specific to MoE.

\paragraph{Our question.} \emph{When MoE workers train apart and are merged only every $H$ steps, do their
routers and experts stay aligned---and if not, what fails and how do we fix it?} We answer this with a
controlled study on a single GPU, simulating 2 or 4 workers exactly (Section~\ref{sec:setup}). We vary
how often workers sync, how load is balanced, and how the sync is split between three parts of the
model: the \emph{shared layers} that every token uses (embeddings, attention, norms), the \emph{router},
and the \emph{MoE layers} (the expert weights). We compare every MoE run with a dense model that has the
same active size, so we can separate the cost every model pays for syncing less often from the extra
cost that comes from being an MoE.

\paragraph{Main findings.}
\begin{enumerate}
\item \textbf{The MoE-specific cost is small and stable.} Syncing less often hurts both dense and MoE
models, and the MoE pays only 0.02--0.03 more validation loss than the dense model at the same interval.
This extra cost does not grow from $H{=}16$ to $H{=}256$, and it holds across two load-balancing methods,
two seeds, two worker counts and three outer learning rates (Sections~\ref{sec:res-cost} and
\ref{sec:res-outer}).
\item \textbf{Routers stay aligned, and merging does not break the model.} Late in training, workers
pick the same experts for 94--97\% of tokens. Most of the disagreement is early in training. Merged models
are as well balanced as the workers and their experts are just as specialized
(Sections~\ref{sec:res-router} and~\ref{sec:res-balance}).
\item \textbf{The real failure: MoE layers that lag behind.} Syncing the MoE layers four times less often
than the shared layers is tempting, because experts hold about 72\% of the parameters. It is also the
one clear failure in our study: validation loss rises by up to 0.95 over syncing everything together, and
it is worse than syncing everything less often while sending more data (Section~\ref{sec:res-schedule}).
\item \textbf{Router-focused fixes are not needed.} Syncing the router more often halves how far it
drifts but does not change the loss. Weighting each expert by its token counts when averaging, and
averaging or not averaging the balancing bias, also make no measurable difference
(Section~\ref{sec:res-fixes}).
\end{enumerate}

\paragraph{Why it matters.} For anyone training an MoE across loosely connected machines, the result is
reassuring with one firm exception. DiLoCo-style training costs an MoE little beyond what it costs a dense
model, and there is no need for special router handling. But the bandwidth savings should come from
syncing \emph{everything} less often, never from letting the expert weights fall behind the rest of the
model.

\section{Background in Plain Terms}
\label{sec:background}
\paragraph{DiLoCo.} Each of $K$ workers starts from the same weights and trains on its own stream of data
for $H$ steps with an ordinary optimizer (here AdamW). Each worker's total change over those $H$ steps is
then averaged across workers, and a second, \emph{outer} optimizer applies that average to the shared
copy of the model. Following \citet{douillard2023diloco}, the outer optimizer is SGD with Nesterov
momentum. Every worker then restarts from the updated shared copy. When $H{=}1$ and the outer step simply
copies the average, this is close to ordinary data parallelism. Larger $H$ means less communication.

\paragraph{Routers and load balance.} In each MoE layer, the router scores every expert for every token
and keeps the top two. If some experts get far more tokens than others, compute is wasted and the busy
experts learn more. Two common remedies are an \emph{auxiliary loss} that penalizes uneven routing
\citep{lepikhin2021gshard,fedus2022switch} and \emph{auxiliary-loss-free} balancing, which keeps a small
per-expert bias that is nudged up for under-used experts and down for over-used ones
\citep{wang2024lossfree}. The bias is not learned by gradients, so under DiLoCo we have to choose whether
to average it across workers at each sync or let each worker keep its own.

\paragraph{Splitting the sync.} We treat the model as three groups of weights: the shared layers, the
router, and the MoE layers. Each group can be synced on its own schedule. The default syncs all three
every $H$ steps. We also try syncing the router four times as often, and syncing the MoE layers four
times less often.

\paragraph{What we measure.}
\begin{itemize}
\item \emph{Gap}: final validation loss minus that of a fully synchronous run that saw exactly the same
tokens. \emph{MoE extra cost}: the MoE's gap minus the dense model's gap at the same setting.
\item \emph{Router agreement}: on a fixed set of held-out tokens, the share of top-2 expert choices that
two workers make in common, measured just before each merge and averaged over all worker pairs.
\item \emph{Imbalance} (MaxVio): how much more load the busiest expert gets than an even split would
give it (0 means perfectly even).
\item \emph{Specialization}: how much a token's identity tells us about which expert it goes to,
measured as normalized mutual information. Higher means experts have clearer roles.
\item \emph{Merge effect}: loss of the merged model minus the average loss of the workers just before the
merge. Negative means merging helps.
\item \emph{Drift}: how far a worker's weights move away from the shared copy between syncs, relative to
the size of the weights, measured separately for each group.
\item \emph{Data sent}: the bytes each worker sends over a whole run, counting 32-bit numbers.
\end{itemize}

\section{Related Work}
\label{sec:related}
\paragraph{Low-communication training.} Local SGD and federated averaging showed that workers can take
many local steps between averages \citep{stich2019localsgd,mcmahan2017fedavg}. DiLoCo brought this to
language-model pretraining with an inner AdamW and an outer Nesterov step \citep{douillard2023diloco}.
Streaming DiLoCo syncs different pieces of the model at staggered times to lower peak bandwidth
\citep{douillard2025streaming}. SparseLoCo compresses what is sent \citep{sarfi2025sparseloco}, and
Decoupled DiLoCo removes the need for workers to wait for each other \citep{douillard2026decoupled}. Both
include an MoE model among their test cases and report competitive loss. DES-LOC syncs model weights
and optimizer states at different rates \citep{iacob2026desloc}. None of these studies looks at what
happens inside the MoE, separates the MoE-specific cost from the general one, or tests syncing the experts
at a different rate from the rest of the model.

\paragraph{MoE models under averaging and merging.} In federated fine-tuning with very different data on
each client, routers prefer different experts and experts with the same index take on different roles,
which calls for special alignment when averaging \citep{fang2026fedalign}. When separately fine-tuned
MoE models are merged once, the merged router can stop sending tokens to the right experts and needs to be
recalibrated \citep{huang2026harc}. Our setting differs from both: workers draw from the same data
distribution, they start from the same weights, and they are merged many times throughout pretraining.
We find that in this setting the router is not the weak point.

\paragraph{Load balancing.} The auxiliary loss of GShard and Switch Transformer
\citep{lepikhin2021gshard,fedus2022switch} and auxiliary-loss-free bias balancing
\citep{wang2024lossfree,jin2026idbalancing} are both widely used. To our knowledge, no earlier work tests
how the bias-based method behaves when workers are averaged periodically.

\paragraph{Router drift in reinforcement learning.} In MoE reinforcement learning, the experts chosen
when generating samples can differ from those chosen during training, which hurts learning
\citep{ma2025r3,jin2026rdc}. This is a different kind of drift from ours and we do not study reinforcement
learning, but we return to the connection in Section~\ref{sec:limitations}.

\section{Experimental Setup}
\label{sec:setup}
\paragraph{Model and data.} We train decoder-only language models from scratch in the style of
Qwen3-MoE \citep{yang2025qwen3}: eight experts per layer with top-2 routing and no shared expert
(Table~\ref{tab:setup}). The model has about 78M parameters, of which about 56.6M (72\%) are expert
weights, and about 17M are active per token, not counting embeddings. The dense control replaces each MoE
layer with a single feed-forward block of the same active width. We train on FineWeb-Edu
\citep{penedo2024fineweb} with the GPT-2 tokenizer \citep{radford2019gpt2}.

\paragraph{Same tokens everywhere.} Each worker reads its own stream of training sequences. The fully
synchronous baseline reads exactly the same streams and averages gradients at every step, so every
comparison between DiLoCo and its baseline uses the same tokens and the same total compute. With four
workers, each run sees about 403M tokens.

\paragraph{Simulating workers on one GPU.} Between syncs, DiLoCo workers do not talk to each other. We use
this to run them one after another on a single NVIDIA T4: worker 1 trains for its steps, then worker 2,
and so on, after which the workers are merged. This gives the same result as running them side by side.
Only the wall-clock time differs, and we do not report wall-clock speedups. Each worker keeps its own
optimizer state and data stream between syncs. Checkpoints are written every 15 minutes, and a test
confirmed that a run stopped and resumed partway through produces bit-identical weights to an
uninterrupted run (Appendix~\ref{app:impl}).

\paragraph{Runs.} Table~\ref{tab:runs} lists the 35 runs. Each changes one thing relative to a reference.
Seed-1 repeats show how much results move from run to run: two seeds of the same DiLoCo setting differ by
0.005--0.008 in final validation loss, and synchronous runs by at most 0.001
(Appendix Table~\ref{tab:seeds}).

\begin{table}[!htbp]
\centering
\includegraphics{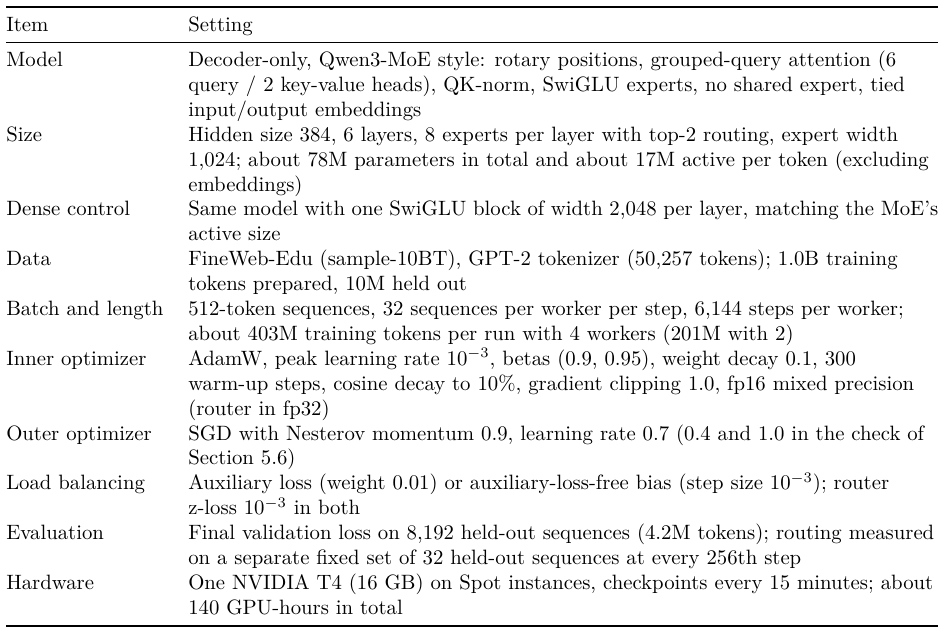}
\caption{Model, data, training and hardware settings.}
\label{tab:setup}
\end{table}

\begin{table}[!htbp]
\centering
\includegraphics{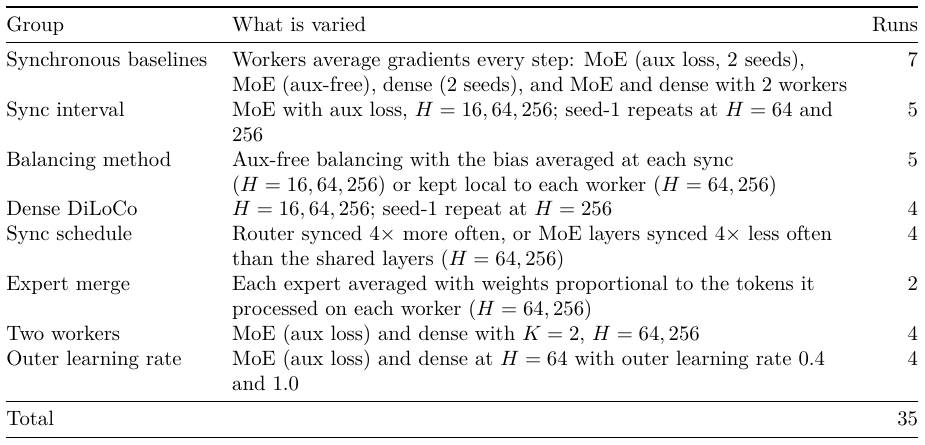}
\caption{The 35 training runs. $H$ is the number of steps between syncs; $K$ is the number of workers
(4 unless stated).}
\label{tab:runs}
\end{table}

\FloatBarrier
\section{Findings}
\label{sec:results}

\subsection{The MoE-specific cost of syncing less often is small and stable}
\label{sec:res-cost}
\begin{figure}[!htbp]
\centering
\includegraphics[width=\linewidth]{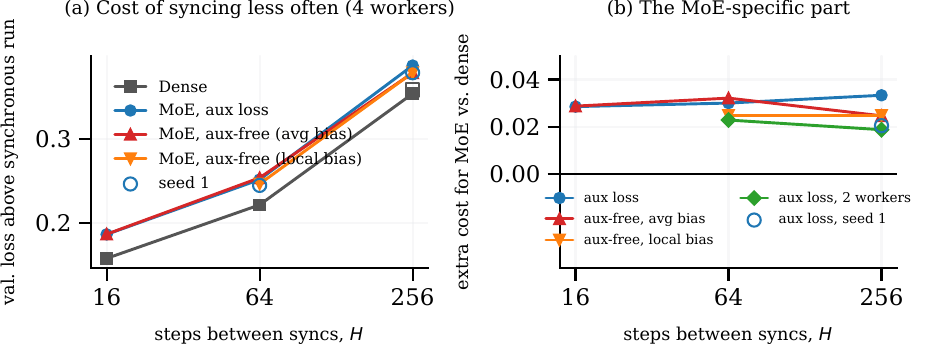}
\caption{(a) Final validation loss above the matching synchronous run, for four workers. Hollow markers
are seed-1 repeats. (b) The MoE-specific part: the MoE's gap minus the dense model's gap at the same
setting. It stays between 0.02 and 0.03 as the sync interval grows sixteen-fold.}
\label{fig:cost}
\end{figure}

Figure~\ref{fig:cost} and Table~\ref{tab:cost} show what syncing less often costs. Both model types pay a
clear price that grows with $H$: with four workers, the dense model ends 0.158, 0.222 and 0.354 above its
synchronous baseline at $H{=}16$, $64$ and $256$. This general cost is well known for DiLoCo and is not
our focus.

The MoE pays almost the same price. Its extra cost on top of the dense model's is 0.029, 0.030 and 0.033
with the auxiliary loss, and 0.025--0.032 with auxiliary-loss-free balancing. Three things about this
number matter. It is \textbf{small}: between 7\% and 15\% of the MoE's total gap, so most of what DiLoCo
costs an MoE is the same cost a dense model pays. It is \textbf{flat}: it does not grow as $H$ goes from
16 to 256, even though the overall gap more than doubles. And it is \textbf{real}: it is positive in all
11 comparisons we have, between +0.019 and +0.033, and the smallest value is more than twice the
seed-to-seed spread. With two workers it is slightly smaller (0.023 and 0.019), which suggests it grows
with the number of workers rather than with the time between syncs.

The MoE also keeps much of its quality lead. Synchronous MoE beats the synchronous dense model by 0.086;
under DiLoCo at $H{=}64$ the lead is 0.056.

\begin{table}[!htbp]
\centering
\includegraphics{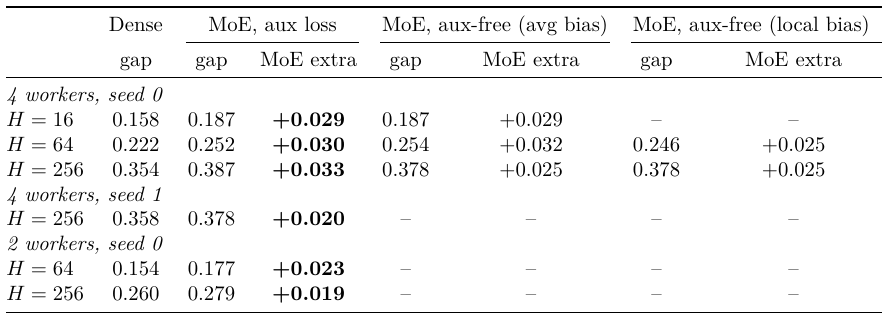}
\caption{Gap to the synchronous baseline and the MoE's extra cost over a dense model at the same
setting. Aux-free runs are compared with the aux-free synchronous baseline.}
\label{tab:cost}
\end{table}

\subsection{Routers stay aligned}
\label{sec:res-router}
\begin{figure}[!htbp]
\centering
\includegraphics[width=\linewidth]{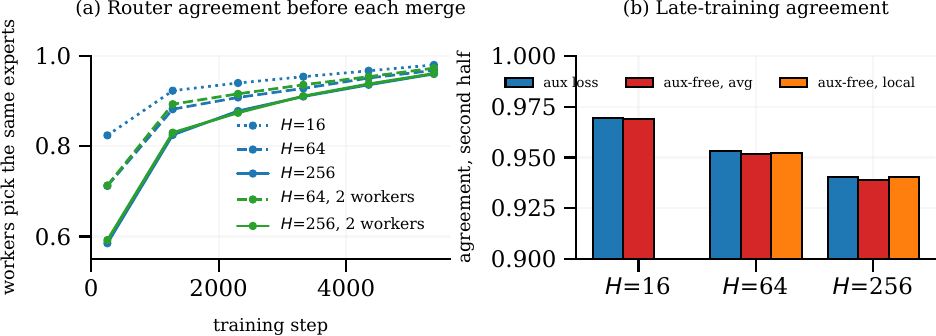}
\caption{(a) Share of top-2 expert choices that workers make in common, measured just before merges.
Disagreement is concentrated early in training. (b) Agreement averaged over the second half of training
for each balancing method (four workers).}
\label{fig:router}
\end{figure}

If DiLoCo were going to break an MoE, the first sign would be workers disagreeing about where to send
tokens. Figure~\ref{fig:router} shows that this happens mostly early on. At step 256, workers agree on
82\%, 71\% and 59\% of expert choices for $H{=}16$, $64$ and $256$. Agreement then climbs steadily, and
over the second half of training it averages 94--97\% in every run with the default schedule, including
two workers and auxiliary-loss-free balancing. The full probability distributions the routers assign are
nearly identical too (Jensen--Shannon divergence at most 0.0016). Longer intervals lower agreement only a
little: from 0.969 at $H{=}16$ to 0.940 at $H{=}256$.

Merging does not hurt either. With four workers and $H \ge 64$, the merged model is about 0.02 better on
the probe set than the workers were just before the merge; at $H{=}16$ the two are equal. With two
workers, merging costs a little (+0.011 and +0.014).

\subsection{Load balance and specialization survive the merge}
\label{sec:res-balance}
A merge could still be harmful if it upset how evenly work is spread across experts. It does not
(Table~\ref{tab:routing}). In every run with the default schedule, the merged model's imbalance is within
0.004 of the workers' imbalance just before the merge. Final imbalance on a larger held-out set stays
close to the synchronous level: 0.095--0.136 with the auxiliary loss (0.089--0.096 synchronous), and
0.019--0.030 with auxiliary-loss-free balancing (0.023 synchronous). The auxiliary-loss-free method keeps
its roughly four-fold balance advantage under DiLoCo, whether its bias is averaged or kept local.

Experts also keep their roles. Specialization ends at 0.42--0.44 in every DiLoCo run with the default
schedule, the same as or slightly above the synchronous runs (0.42 and 0.41).

\begin{figure}[!htbp]
\centering
\includegraphics[width=\linewidth]{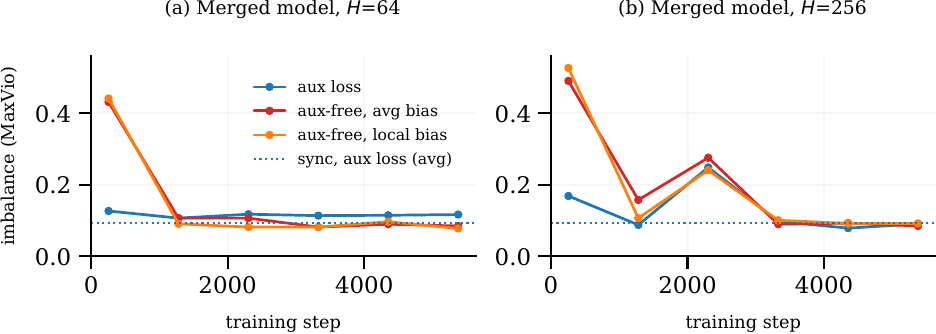}
\caption{Expert imbalance of the merged model during training. Auxiliary-loss-free balancing starts with
a large spike at the first merges and then balances better than the auxiliary loss. The dotted line is
the synchronous auxiliary-loss run.}
\label{fig:balance}
\end{figure}

Two short-lived spikes are worth noting (Figure~\ref{fig:balance}). First, with auxiliary-loss-free
balancing, the merged model is badly unbalanced at the first merges: imbalance reaches 0.43--0.53 at
step 256 for $H \ge 64$, compared with 0.17 in its synchronous run. The bias has not yet settled when the
workers first drift apart. It is back to normal levels by step 1{,}280. Second, every run with $H{=}256$
except the lagging-experts one shows an imbalance spike in the merged model at step 2{,}304 (0.22--0.29),
across both seeds and both worker counts, which is gone at the next measurement. We report it as an
observation; we have not found its cause. Both spikes fade quickly.

\begin{table}[!htbp]
\centering
\includegraphics[width=\linewidth]{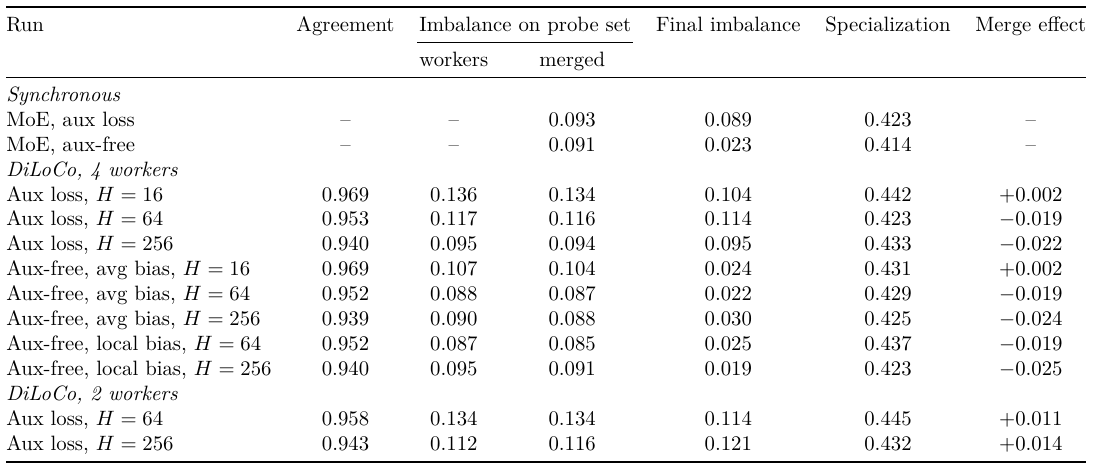}
\caption{Routing health. Agreement, probe-set imbalance and merge effect are averaged over the second
half of training. Final imbalance and specialization are measured on the final model with 256 held-out
sequences.}
\label{tab:routing}
\end{table}

\subsection{The real failure: MoE layers that lag behind the shared layers}
\label{sec:res-schedule}
\begin{figure}[!htbp]
\centering
\includegraphics[width=\linewidth]{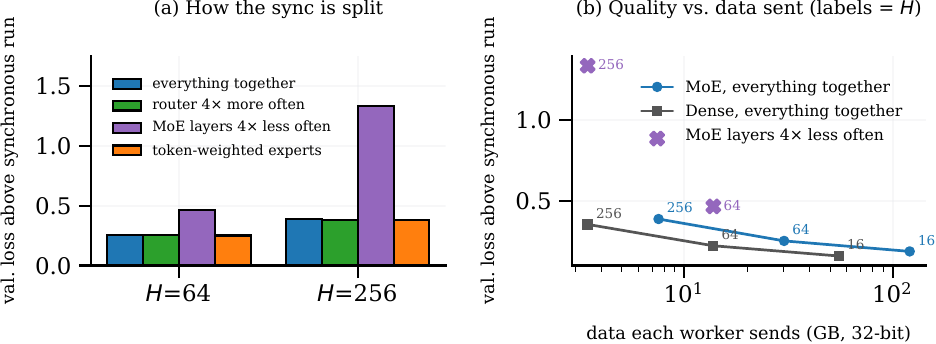}
\caption{(a) Gap to the synchronous run for different ways of splitting the sync. (b) Gap against the
data each worker sends over a run. Syncing the MoE layers less often (crosses) is worse than simply
syncing everything less often, even when it sends more data.}
\label{fig:schedule}
\end{figure}

Since the experts hold 72\% of the weights, an obvious way to save bandwidth is to sync them less often
than the rest of the model. We tried syncing the MoE layers every $4H$ steps while the shared layers and
router sync every $H$ steps. This cuts the data each worker sends by more than half (30.1\,GB to 13.8\,GB
at $H{=}64$). It is also the one clear failure in the study (Figure~\ref{fig:schedule},
Table~\ref{tab:schedule}).

At $H{=}64$, the gap to the synchronous baseline nearly doubles, from 0.252 to 0.465. At $H{=}256$ it
reaches 1.335, so validation loss is 0.95 worse than syncing everything together. The damage happens at
the merges. Normally merging helps a little; here every merge \emph{raises} the probe loss, by 0.14 at
$H{=}64$ and 0.64 at $H{=}256$. Between syncs the expert weights drift 2.6 to 3.3 times further from the
shared copy than in the default schedule, while the shared layers keep moving with everyone else. When
they are finally merged, the averaged experts no longer fit the averaged shared layers around them.

This schedule is not even a good trade. Syncing \emph{everything} every 256 steps sends less data than the
lagging-experts schedule at $H{=}64$ (7.5\,GB vs.\ 13.8\,GB) and still ends with a smaller gap (0.387 vs.\
0.465). If bandwidth is the constraint, a longer interval for the whole model is the better choice.

\begin{table}[!htbp]
\centering
\includegraphics[width=\linewidth]{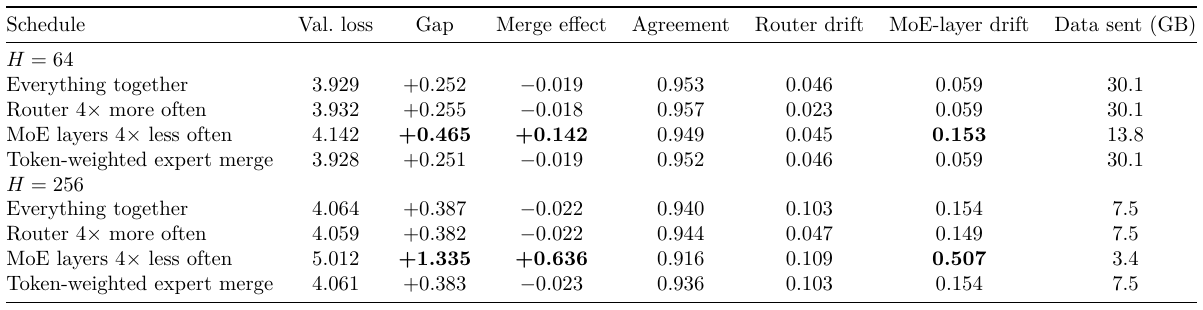}
\caption{How the sync is split. Drift is how far each group of weights moves from the shared copy between
syncs, relative to its size. Data sent is per worker over the whole run, counting 32-bit numbers.}
\label{tab:schedule}
\end{table}

\subsection{Router-focused fixes are not needed}
\label{sec:res-fixes}
We went into this study expecting router drift to be the main risk, so we tested three fixes aimed at it.
None helps (Table~\ref{tab:schedule} and Table~\ref{tab:cost}).
\begin{itemize}
\item \textbf{Syncing the router four times as often} halves how far it drifts between syncs (0.046 to
0.023 at $H{=}64$, 0.103 to 0.047 at $H{=}256$) and nudges agreement up by 0.004. The final loss changes
by +0.003 and $-$0.005, inside seed-to-seed variation.
\item \textbf{Averaging each expert by the number of tokens it processed on each worker}, instead of a
plain average, changes the loss by $-$0.001 and $-$0.004.
\item \textbf{Keeping the balancing bias local} instead of averaging it changes the loss by $-$0.007
and $+$0.0002 and leaves balance unchanged.
\end{itemize}
Together with Section~\ref{sec:res-schedule}, this points to a clear picture: the router is not the
fragile part of an MoE under DiLoCo. The fragile part is keeping the experts in step with the shared
layers they work alongside.

\subsection{Checking the outer learning rate}
\label{sec:res-outer}
\begin{figure}[!htbp]
\centering
\includegraphics[width=\linewidth]{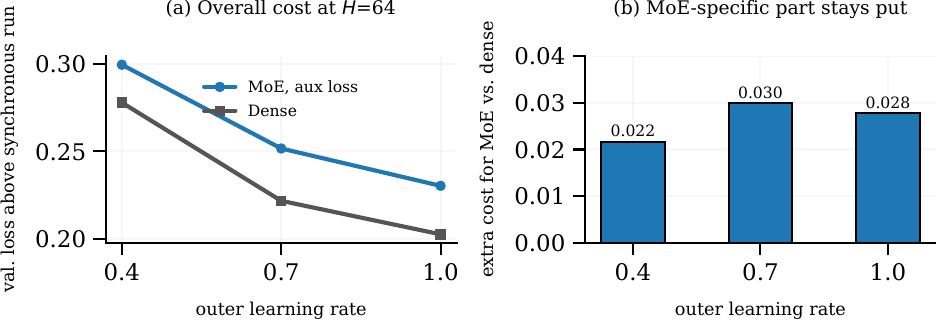}
\caption{Outer learning rate at $H{=}64$. (a) Both models improve with a larger outer step. (b) The
MoE's extra cost over the dense model stays between 0.02 and 0.03.}
\label{fig:outer}
\end{figure}

All runs above use the outer learning rate 0.7 suggested by \citet{douillard2023diloco}, which was not
tuned for our scale. The overall DiLoCo gap in our runs is large; for example, four workers at $H{=}16$
only match a two-worker synchronous run. A reader could fairly ask whether an untuned outer step is
distorting the comparison. We therefore reran the MoE and dense models at $H{=}64$ with outer learning
rates 0.4 and 1.0 (Figure~\ref{fig:outer}, Table~\ref{tab:outer}).

Raising the outer learning rate to 1.0 helps both models by about the same amount (MoE gap 0.252 to
0.230, dense 0.222 to 0.203), and lowering it to 0.4 hurts both. The MoE's extra cost stays at 0.022,
0.030 and 0.028 across the three values, within seed-to-seed variation, and router agreement barely moves
(0.948--0.955). Tuning the outer step therefore explains only a small part of the overall gap, and does
not change the MoE-specific result. Since 1.0 was the best value we tried and the edge of our range, the
best setting may be higher. The lagging-experts failure (0.21 and 0.95 worse than syncing everything
together) is 10 to 40 times larger than the 0.02 gained by tuning the outer learning rate, so it cannot be
an artifact of this choice.

\begin{table}[!htbp]
\centering
\includegraphics{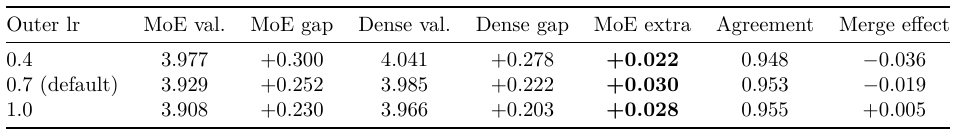}
\caption{Outer learning rate check at $H{=}64$ with four workers.}
\label{tab:outer}
\end{table}

\section{What This Means in Practice}
\label{sec:practice}
\paragraph{DiLoCo-style training is a reasonable choice for MoE models.} In our runs, the extra cost of
being an MoE is a few hundredths of a nat and does not grow with the sync interval. Choose the interval
for the communication budget as you would for a dense model.

\paragraph{Keep the MoE layers in lockstep with the shared layers.} Never sync the expert weights less
often than the attention and embedding weights around them. If you need to send less data, lengthen the
interval for the whole model.

\paragraph{Do not spend effort on the router.} Syncing it more often, token-weighted expert averaging and
special handling of the balancing bias gave no benefit here.

\paragraph{Auxiliary-loss-free balancing works, but watch the start.} It keeps its balance advantage under
DiLoCo. Expect a large but short-lived imbalance at the first merges; a few synchronous warm-up steps or a
shorter interval early on are simple ways to soften it, although we did not test them.

\paragraph{Count bytes, not just steps.} Because every expert is synced, our MoE sends about 2.2 times as
much data per sync as the dense model of the same active size. When two setups are compared at the same
interval, the MoE looks better; when they are compared at the same data sent, its lead shrinks. Roughly
interpolating our dense runs, it largely disappears at our scale. Results should state which comparison
they make.

\paragraph{Log router agreement.} It is cheap to compute, it showed exactly where workers diverged, and it
would flag a broken setup long before the loss does.

\section{Limitations}
\label{sec:limitations}
\textbf{Scale.} We study one model size (78M total, 17M active parameters, eight experts) trained on about
400M tokens. Larger models, many more fine-grained experts or longer training could change the numbers,
in particular the size of the MoE-specific cost. \textbf{Simulated workers.} Workers run one after another
on one GPU. This is exact for the training math but says nothing about wall-clock speed, network
behaviour or slow workers. \textbf{Seeds.} We have second seeds for the key comparisons only; other
settings use one seed, and differences smaller than about 0.01 should be read with that in mind.
\textbf{Outer optimizer.} We checked three outer learning rates at one interval; the best value may lie
above the range we tried. \textbf{Data.} All workers draw from the same data distribution. With very
different data per worker, as in federated settings, routers may drift much more \citep{fang2026fedalign}.
\textbf{Unexplained spike.} The imbalance spike at step 2{,}304 for $H{=}256$ is reported but not
explained. \textbf{Scope.} This is a pretraining study. Whether the findings carry over to
low-communication or asynchronous reinforcement learning of MoE models, where a related kind of router
drift is known to cause trouble \citep{ma2025r3,jin2026rdc}, is left for future work.

\section{Conclusion}
\label{sec:conclusion}
We asked whether MoE models stay healthy when their workers train apart and meet only every few hundred
steps. Mostly, they do. Routers keep agreeing on where tokens go, merged models stay balanced, experts keep
their roles, and the extra cost of being an MoE stays at a few hundredths of a nat no matter how long the
interval. The one thing that clearly breaks the model is letting the expert weights fall behind the shared
layers: it looks like an easy bandwidth saving, but it costs far more than it saves. For distributed MoE
training with DiLoCo-style data parallelism, the rule is simple: sync the MoE layers in lockstep with
the shared layers, and save bandwidth by syncing everything less often.

\paragraph{Code and data.} The training code, run logs and the measured data behind every table and
figure are available at \url{https://github.com/ethxin0011/DiLoCoMoE_Parallelism}.

\FloatBarrier

\appendix
\section{Implementation Details}
\label{app:impl}
\paragraph{Workers and merges.} All $K$ workers and their optimizer states stay on the GPU. Between syncs
they train one after another; at a sync, each group of weights that is due is averaged, and its outer
optimizer (one per group) applies the average change to the shared copy, which is then copied back to
every worker. Groups on different schedules (Section~\ref{sec:res-schedule}) use intervals that divide
one another, so every sync point is well defined. For the token-weighted merge, each expert's average is
weighted by the number of tokens that expert processed on each worker since the last sync.

\paragraph{Load balancing.} With auxiliary-loss-free balancing, each worker updates its own per-expert bias
after every step from that step's expert counts. At each router sync the shared copy takes the average
bias; with ``avg'' the workers also take it, with ``local'' they keep their own.

\paragraph{Measurements.} Routing is measured every 256 steps (every 1{,}024 for the lagging-experts run
at $H{=}256$) on a fixed set of 32 held-out sequences, taken from a different part of the held-out data
than the validation set. Just before a merge we record each worker's expert choices and router
probabilities; just after it we record the merged model's. Final validation loss uses 8{,}192 held-out
sequences (about 4.2M tokens). All evaluation ran separately from training, on saved model snapshots.

\paragraph{Preemption.} Training ran on preemptible GPUs. Checkpoints were written every 15 minutes,
including partway through a worker's turn, and a self-resubmitting job chain resumed from the latest
checkpoint after each interruption. A test on CPU confirmed that a run stopped and resumed in the middle
of a worker's turn ends with bit-identical weights to an uninterrupted run, and that a corrupted latest
checkpoint falls back cleanly to the previous one.

\section{Additional Results}
\label{app:extra}
\begin{table}[!htbp]
\centering
\includegraphics{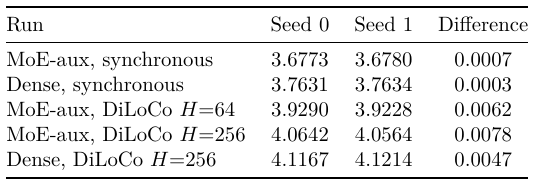}
\caption{Final validation loss for the five settings run with two seeds.}
\label{tab:seeds}
\end{table}

\section{Reproducibility}
\label{app:repro}
All runs used the settings in Table~\ref{tab:setup}. A four-worker MoE run took 4.3--5.8 hours on one T4
and a four-worker dense run 3.5--4.6 hours; the full study used about 140 GPU-hours. The code, the
configuration of every run, the run logs and the data behind every table and figure are available at
\url{https://github.com/ethxin0011/DiLoCoMoE_Parallelism}.
\end{document}